# AlphaResearch: A Self-Evolving Agentic Approach for Alpha Mining and Optimization

Zhehao Yin[1†]
SenseTime Research
Shanghai, China
yinzhehao@sensetime.com

Yifei Li[2‡]
University of Science and Technology of China
Anhui, China
yiflee001@gmail.com

Wencheng Wu[3]
SenseTime Research
Shenzhen China
wuwencheng@sensetime.com

Yishuo Zhang[4]
SenseTime Research
Beijing, China
zhangyishuo@sensetime.com

Jie Yan[5†]
SenseTime Research
Beijing, China
yanjie@sensetime.com

## ABSTRACT

Automated alpha mining aims to extract predictive signals from noisy, nonstationary financial data. However, existing frameworks primarily focus on guiding factor search directions while struggling to systematically refine accumulated factor libraries or evolve the mining methodology itself. To address this limitation, we propose AlphaResearch, a self-evolving agentic approach that integrates automated factor discovery with feedback-guided factor refinement. The first stage constructs a parent-factor library through hypothesis generation, factor evaluation, trajectory evolution, and knowledge accumulation. The second stage employs Pairwise Factor Feedback Refinement (PFFR), which shifts the focus from factor-level selection toward modification-level feedback. By generating localized modifications of existing factors and evaluating the resulting child factors relative to their parents under a unified protocol, PFFR associates specific modifications with changes in predictive performance. Successful modification patterns and failure experiences are progressively distilled into reusable natural-language refinement skills that guide subsequent factor optimization. A validation-based selection mechanism identifies the skill used for final refinement without updating the underlying language model parameters. We evaluate AlphaResearch against 16 baselines on the CSI300, CSI500, and CSI800 stock universes within the Chinese A-share market, considering both predictive quality and downstream strategy performance, where AlphaResearch achieves the best overall performance with annualized returns of 4.87%, 10.96%, and 10.21%, respectively. Ablation studies further confirm that PFFR—driven by pairwise evaluation and experience accumulation—consistently delivers substantial improvements across all three stock universes. Overall, these findings validate a two-stage paradigm that simultaneously refines existing factors and evolves the optimization methodology itself, achieving stronger factor-mining results.

[†]Correspondence: yinzhehao@sensetime.com, yanjie@sensetime.com

[‡]Work done during an internship at Sensetime.

## 1. Introduction

Financial markets are characterized by high dimensionality, nonstationarity, and substantial noise. Return distributions may exhibit heavy tails (Fama, 1965), volatility varies over time (Engle, 1982), and cross-sectional dependence exists across assets (Pesaran, 2021). Extracting stable predictive signals from historical data is therefore an important task in quantitative investment. In recent years, the application of large language models (LLMs) to financial understanding and return prediction has attracted attention (Lopez-Lira and Tang, 2023). Their reasoning and code-generation capabilities further support automated workflows spanning research hypotheses, factor construction, and backtesting evaluation.

Representative existing studies primarily focus on end-to-end alpha mining. AlphaAgent (Tang et al., 2025) uses regularized exploration to mitigate candidate factor homogenization and signal decay; R&D-Agent-Quant (Li et al., 2025) jointly iterates on factors and predictive models through collaboration between research and development agents; QuantaAlpha (Han et al., 2026) takes complete research trajectories as the objects of evolution, expands search through mutation and crossover, and controls generation through semantic consistency, complexity, and redundancy constraints. These methods connect natural-language research ideas with executable verification, enabling large-scale factor exploration and feedback-driven candidate revision.

The limitation of these studies is that they can only improve the direction of factor search and cannot optimize the factor mining tools themselves, which can easily lead to over searching in the local factor space and reach the upper limit of the current factor mining capability. Therefore, the self evolution of factor mining tools is an important issue, which can solve the difficulty of the upper limit of factor mining ability being hindered by factor mining tools, thereby improving the upper limit of factor mining framework's ability. At the same time, current related work is focused on end-to-end factor mining of quantity and price data, which cannot achieve continuous optimization of existing factor libraries. The factors mined are prone to duplication with existing factors, leading to the problem of wasted computing resources. There is currently insufficient research on how to treat existing factor libraries as explicit optimization objects, systematically optimize them, and learn cross factor and cross time experience. Therefore, the focus of this study is to establish a factor mining framework that can optimize factor mining tools, link specific modifications with performance changes through paired parent-child factor evaluations, accumulate reusable optimization experience, and ultimately optimize factor mining tools and existing factor libraries.

To solve the problem, we propose AlphaResearch, a self-evolving agentic approach for alpha mining and optimization, which can achieve pairing evaluation based on local modifications for existing factor libraries, extract the relationship between specific modifications and performance differences, and form optimization experience. Then, the optimization experience can be transformed into skills to optimize the existing factor library. The first stage constructs a parent-factor library through trajectory-based hypothesis generation, factor construction, evaluation, mutation, crossover, and knowledge accumulation. Building upon the resulting factor library, the second stage introduces Pairwise Factor Feedback Refinement (PFFR), which formulates existing factor improvement as a feedback-driven refinement process. Specifically, PFFR generates child factors conditioned on parent-factor information and an evolving refinement skill, evaluates parent–child performance differences under a unified protocol, and converts successful and unsuccessful modification outcomes into reusable refinement knowledge. The refinement skill is iteratively updated based on execution feedback, while a separate validation-based selection mechanism preserves the best-performing skill for final factor generation. This design enables AlphaResearch to extend automated factor mining to systematic optimization of existing factors, while optimizing factor mining tools. We conduct experiments on Chinese A-share market. The results show that, under the adopted experimental settings, AlphaResearch achieves better factor predictive ability and strategy performance than the compared baselines, while optimized child factors also improve their ability to identify future returns.

Our main contributions are summarized as follows:

- We propose AlphaResearch, a self-evolving agentic approach that integrates automated alpha mining with systematic alpha optimization. The first stage constructs a parent-factor library through the self-evolving agent-based factor mining, while the second stage further refines existing factors to improve their predictive capability, extending automated alpha research from alpha discovery to alpha optimization.
- We introduce PFFR, a factor refinement mechanism that learns reusable optimization knowledge from paired parent–child factor evaluations. By pairwise feedback and learning experience, PFFR progressively distills successful modification patterns and failure experience into natural-language refinement skills. This method optimizes factor mining tools, allowing the agent to mine deeper in factors space.
- We conducted end-to-end comparative experiments on the CSI300, CSI500, and CSI800 stock pools, comparing them with 16 baselines. The results showed that AlphaResearch achieved the best factor prediction ability and strategy performance compared to all baselines. At the same time, the ablation experiment demonstrated the importance of the factor optimization module based on PFFR for factor mining.

# 2. Related Work

## 2.1 Alpha Mining

Recent advances in automated alpha mining have progressively extended factor discovery from symbolic expression generation to feedback-driven agentic exploration. FAMA (Li et al., 2024) and Alpha-GPT (Wang et al., 2025) leverage LLMs to translate research hypotheses into executable factors. AlphaSAGE (Chen et al., 2025), AlphaJungle (Shi et al., 2025b), and AlphaForge (Shi et al., 2025a) further improve factor exploration and utilization through structured search, iterative generation, and dynamic factor combination.

Agent-based frameworks integrate hypothesis generation, implementation, and empirical evaluation into closed-loop research processes. AlphaAgent (Tang et al., 2025) introduces regularized exploration to mitigate factor homogenization and decay; R&D-Agent-Quant (Li et al., 2025) jointly optimizes factors and predictive models; CogAlpha (Liu et al., 2025) combines code-level representations with evolutionary search; and QuantaAlpha (Han et al., 2026) evolves complete research trajectories through mutation and crossover. More recently, FactorMiner (Wang et al., 2026) incorporates structured experience memory and callable evaluation skills, while AlphaSchema (Yi et al., 2026) improves exploration through semantic decomposition and surrogate-guided search.

Despite these advances, existing frameworks primarily focus on how to optimize the direction of factor mining, while comparatively limited attention has been paid to evolving how to improve the factor mining framework. Moreover, discovery-oriented exploration may yield redundant factors when accumulated factor libraries already exist. AlphaResearch addresses these limitations by treating both existing factors and the underlying refinement skills as explicit optimization objects, extending automated alpha mining from factor discovery to systematic factor optimization.

## 2.2 Self-Evolving Agents

Self-evolving agents leverage execution feedback to improve their reasoning, actions, and optimization mechanisms. Self-Refine (Madaan et al., 2023) and Reflexion (Shinn et al., 2023) improve subsequent outputs through iterative feedback and verbal reflection. SE-Agent (Lin et al., 2025), AlphaEvolve (Novikov et al., 2025), and Controlled Self-Evolution (Hu et al., 2026) extend this paradigm to trajectory-level and program-level evolution.

Another line of research evolves the instructions and skills governing agent behavior. TextGrad (Yuksekgonul et al., 2024) and GEPA (Agrawal et al., 2025) optimize textual variables and prompts through natural-language feedback, while EvoFSM (Zhang et al., 2026) enables structured workflow evolution. SkillOpt (Yang et al., 2026) further treats reusable skill documents as trainable state, distilling execution feedback into iterative skill updates without modifying the underlying model parameters.

Building upon these advances, we introduce Pairwise Factor Feedback Refinement (PFFR), which shifts the feedback granularity from factor-level evaluation to modification-level evaluation. By comparing parent and child factors under a unified evaluation protocol, PFFR associates localized modifications with changes in predictive performance and distills these outcomes into reusable refinement skills. This mechanism enables the agent to improve not only existing factors but also the methodology governing their refinement, establishing a self-evolving paradigm for automated alpha research.

# 3. Problem Formulation

## 3.1 Alpha Mining

### *3.1.1 Alpha Mining*

The alpha mining task aims to learn an alpha factor f from a market feature tensor $X \in \mathbb{R}^{N \times T \times D}$ for a stock universe $S=\{s_1,\cdots,s_N\}$ and a time horizon $T=\{t_1,\cdots,t_T\}$. At each time $t \in T$, the factor produces a signal from the feature slice $X_t \in \mathbb{R}^{N \times D}$ that is used to predict the cross-sectional return $y_{t+1} \in \mathbb{R}^N$. In notation, an alpha can be written as $f(X_{\leqslant t}) \rightarrow y_{t+1}$, where $y_{t+1}$ denotes the realized returns at time $t+1$. Accordingly, we formulate alpha mining as the following optimization:

$$f^\star = \underset{f \in \mathrm{F}}{\mathrm{argmax}}\{\mathrm{L}(f(X), y) - \lambda \mathrm{R}(f)\} \tag{1}$$

where $F$ denotes the space of all possible factor expressions, $y$ is the ground-truth return target (e.g., next-day returns), $L(\cdot)$ measures predictive effectiveness, $R(\cdot)$ is a regularization term that encourages simplicity and novelty of the expression, and $\lambda$ balances utility and regularization.

#### *3.1.2 Alpha Mining Trajectory*

Distinct from purely data-driven pipelines, we introduce market hypotheses $h \in H$ to guide LLM-based factor construction. Each alpha mining run follows an end-to-end workflow from hypothesis generation to factor generation and backtesting evaluation (see Section 4.1). We represent each run by a mining trajectory, defined as an ordered sequence $\tau=(s0,a0,s1,a1,\ldots,sn)$, where $s0$ denotes the initial mining context (e.g., market context and optional user-provided seeds), $ai$ is the action taken at step $i$ by the multi-agent system, and $sn$ is the terminal state containing the evaluated result of this run. The quality of a trajectory is measured by its terminal reward:

$$R(\tau) = \mathrm{L}(f_\tau(X), y) - \lambda \mathrm{R}(f_\tau) \tag{2}$$

where $f_\tau$ denotes the factor produced by trajectory $\tau$.

#### *3.1.3 Objective*

Our objective is to learn a trajectory generation policy $\pi$ for the multi-agent system that maximizes the expected terminal reward of the generated mining trajectory:

$$\pi^\star = \underset{\pi}{\mathrm{argmax}}\mathbb{E}_{\tau \sim \pi}[R(\tau)] \tag{3}$$

where $\tau \sim \pi$ denotes the trajectory induced by repeatedly applying $\pi$ from the initial state $s_0$.

### 3.2 Factor Optimization

#### *3.2.1 Child Factor Generation*

Let the existing parent-factor library be $\mathrm{P}_p \subseteq \mathrm{F}$, where $\mathrm{F}$ is the factor space and the parent factor is $f_{p,i} \in \mathrm{P}_p$. Let $\sigma \in \Sigma$ denote a natural-language skill document, where $\Sigma$ is the admissible skill space. The skill encodes procedural knowledge that guides factor modification without changing the parameters of the target language model $M$. Given a parent factor and a skill, the generation process $G$ produces an executable child factor:

$$f_{c,i} = G(M, f_{p,i}, \sigma), \qquad f_c \in \mathrm{F} \tag{4}$$

This process uses the language model $M$ to generate a child factor $f_{c,i}$ from an existing parent factor $f_{p,i}$ with the natural-language skill document $\sigma$, rather than merely searching unconditionally for new factors in the expression space.

#### *3.2.2 Parent–child factor evaluation*

Let $\mathrm{D} = (X, y)$ be the evaluation data and $q(f; \mathrm{D})$ a prespecified evaluation metric. Parent and child factors use the same data, valid samples, and computational conventions to calculate the child’s difference from its parent on this metric:

$$\Delta_i(f_{c,i}, f_{p,i}; \mathrm{D}) = q(f_{c,i}; \mathrm{D}) - q(f_{p,i}; \mathrm{D}) \tag{5}$$

When $\Delta_i > 0$, we consider the child factor superior to its parent on this metric. The optimization objective is to maximize the skill document $\sigma$’s ability to improve performance across all factors on dataset $\mathrm{D}$. where $I(\cdot)$ is an indicator function: $I(\Delta_i) = 1$ when $\Delta_i > 0$, and 0 otherwise. If the indicator is equal to 1, it indicates that the sub factor has improved on a specific indicator compared to the parent factor, indicating that the current framework can optimize the predictive ability of the factor.

## 4. Method

AlphaResearch is a two-stage self-evolving framework for alpha mining and optimization. Stage 1 constructs a parent-factor library through research trajectory evolution and knowledge accumulation. Stage 2 introduces Pairwise Factor Feedback Refinement (PFFR), which learns reusable refinement skills from paired parent–child factor evaluations and applies the selected skill to existing factors. Figure 1 illustrates the overall framework. Sections 4.1 explains factor trajectory formation, which is the individual mining workflow. Sections 4.2 explains the first stage, which contains the trajectory-evolution mechanism. Sections 4.3 explains the second stage, which contains PFFR.

### 4.1 Factor-Trajectory Formation

An individual alpha mining run consists of three components: proposing a research hypothesis and analysis, constructing a candidate factor, and performing evaluation. The system assigns these components to agents or tool modules with different responsibilities and stores intermediate results in the same research record. Let $X$ denote the available historical information, $y$ the return labels, $\mathrm{O}$ the operator set, and $c$ the current research context. A run can be summarized as

$$\tau = W(c; X, y, \mathrm{O}) = (h, d, f, c_f, e, b) \tag{6}$$

where $h$ is the economic hypothesis, $d$ the structured semantic description, $f$ the factor expression, $c_f$ the implementation of factor $f$, $e$ the computation and evaluation record, and $b$ the feedback. Here, $c_f$ distinguishes factor code from research context $c$.

#### *4.1.1 Hypothesis Generation*

The mining agent generates economic hypotheses based on research objectives, available market fields, operator constraints, and historical experience:

$$h = A(c, \mathrm{O}) \tag{7}$$

Each hypothesis specifies an economic mechanism, relevant variables, expected signal direction, and parameter settings, providing an interpretable foundation for subsequent factor construction.

#### *4.1.2 Factor generation*

Given an economic hypothesis, the agent first constructs a structured semantic description specifying relevant market variables, time windows, and computational relationships. It then translates the description into a symbolic factor expression using a predefined operator library, where raw market fields serve as leaf nodes and time-series or cross-sectional operators serve as internal nodes. Finally, the expression is converted into executable code for factor computation and evaluation. This structured generation process ensures factor interpretability, computational controllability, and consistency between economic hypotheses and their implementations. To avoid unnecessary expression growth, the current implementation separately constrains expression length and the number of raw fields used.

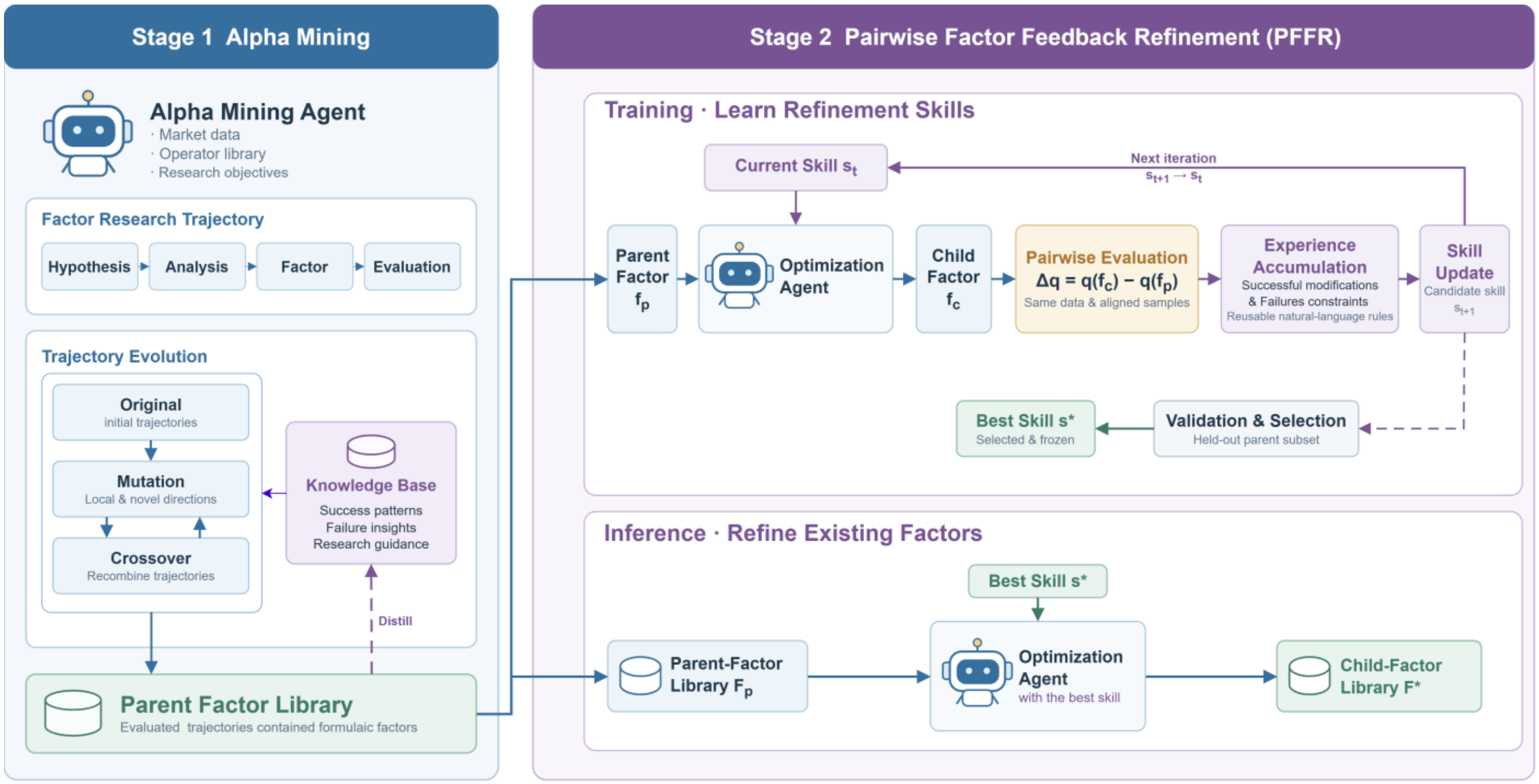

**Figure 1: Overview of the AlphaResearch framework. Stage 1: Alpha Mining. Given price–volume data, an operator library, and research objectives, the mining agent constructs research trajectories encompassing hypothesis formulation, analysis, factor construction, and evaluation. Trajectory mutation and crossover explore new research directions, while a knowledge base distills successful patterns and failure insights to guide subsequent exploration, yielding a parent-factor library. Stage 2: Pairwise Factor Feedback Refinement (PFFR). During training, the optimization agent generates child factors conditioned on the current refinement skill. Each child is evaluated against its parent on the same data and aligned samples, with the performance difference providing feedback for experience accumulation and iterative skill updates. Validation on a held-out subset of parent factors selects the best skill. During inference, the selected skill is frozen and applied to the parent-factor library to produce a refined child-factor library. Skill learning updates reusable natural-language guidance while keeping the underlying language model parameters fixed.**

### *4.1.3 Factor Evaluation*

Candidate factors are evaluated under consistent data-processing and model settings using predictive metrics such as IC and RankIC The evaluation results, economic hypotheses, factor expressions, implementations, and execution feedback are recorded as a complete research trajectory. Both successful and unsuccessful attempts provide historical evidence for subsequent exploration, forming a hypothesis–construction–evaluation–feedback loop.

## 4.2 Self-Evolving Alpha Mining

Inspired by QuantaAlpha (Han et al., 2026), AlphaResearch evolves research trajectories through initialization, mutation, crossover, and knowledge accumulation. Unlike independent factor generation, this process incorporates historical research outcomes into subsequent exploration, enabling iterative factor discovery under a limited search budget.

### *4.2.1 Original*

The planning agent generates diverse initial research directions based on price–volume data and research objectives, covering mechanisms such as price trends, volume changes, short-term reversion, and conditional price–volume relationships. Each direction undergoes the unified mining workflow described in Section 4.1 to construct an initial trajectory population.

### *4.2.2 Mutation*

Given a parent trajectory containing its hypothesis, expression, evaluation metrics, and feedback, the mutation module generates new research directions through four operations. Orthogonal Mutation explores alternative economic mechanisms to diversify research directions. Subtree Mutation modifies local expression components while preserving the overall economic hypothesis. Point Mutation replaces raw input fields while retaining the original expression structure. Hoist Mutation extracts meaningful subexpressions to investigate whether simpler factor structures retain predictive information.

### *4.2.3 Crossover*

The crossover module selects parent trajectories based on historical evaluation results and integrates their economic hypotheses, factor expressions, and research feedback. The mining agent identifies complementary research elements and generates integrated hypotheses, enabling the recombination of potentially effective mechanisms across different trajectories.

### *4.2.4 Knowledge base*

After round $t$ of alpha mining, the framework summarizes the existing factor library through $F$, distilling successful patterns, failure constraints, and suggestions for subsequent exploration to obtain the experience $M_t$ for round $t$. This process can be written as

$$M_t = F\left(\{f_{p,i}\}_t\right) \tag{8}$$

Here, $\{f_{p,i}\}_t$ is the factor library accumulated from all factors generated in round $t$ and earlier rounds. In round $t+1$, experience $M_t$ is incorporated into context $c$ to obtain a new context. This establishes a self-evolving alpha mining framework in which each round searches according to experience from previous rounds, concentrating exploration in cost-effective regions and avoiding repeated searches in extensively explored regions or regions already found to be ineffective, thereby improving mining efficiency.

## 4.3 Pairwise Factor Feedback Refinement

While Stage 1 focuses on discovering promising factors through trajectory-level exploration, we introduce Pairwise Factor Feedback Refinement (PFFR) to systematically improve existing factors. PFFR learns reusable modification knowledge from the relative performance of parent–child factor pairs, progressively updating natural-language refinement skills without modifying the underlying LLM parameters.

### 4.3.1 Refinement-Skill-Conditioned Child-Factor Generation

Given a parent trajectory $\tau_p$ and the current skill $\sigma_s$, the target language model $M$ with frozen parameters generates a child trajectory

$$\tau_c = G(M, \tau_p, \sigma_s) \tag{9}$$

Here, $s$ denotes the skill-optimization step. A parent trajectory is a structured record organized around a single factor; the effective inputs at the current generation stage include the factor name, expression, description, and implementation code. The refinement skill guides the model to identify potential limitations of the parent factor and perform targeted modifications, such as window adjustment, smoothing, normalization, and conditional filtering. Each generated child factor retains an explicit correspondence with its parent and is accompanied by a modification rationale. Execution errors arising from expression parsing, factor computation, or evaluation are returned to the model for correction.

### 4.3.2 Paired Parent–Child Factor Evaluation

For each parent–child trajectory pair, the system aligns factor values and return labels by date and stock and computes daily cross-sectional Spearman correlations on jointly valid stock samples. Let $f(\tau)$ denote the factor corresponding to trajectory $\tau$, and $\rho_t(f; \mathrm{D})$ its RankIC on date $t$. The evaluation metric and parent–child difference are defined as

$$q(f; \mathrm{D}) = |\mathbb{E}[\rho_t(f; \mathrm{D})]| \tag{10}$$

$$\Delta q = q(f(\tau_c); \mathrm{D}) - q(f(\tau_p); \mathrm{D}) \tag{11}$$

A task receives a hard score of 1 only when the pair satisfies the above conditions and $\Delta q > 0$; otherwise, it receives 0. The batch score is the mean score across all parent-trajectory tasks, with execution failures retained in the denominator. The hard score therefore represents the proportion of tasks achieving valid improvement.

### 4.3.3 Feedback-Driven Refinement Skill Update

During training, PFFR accumulates parent–child factor pairs, modification rationales, execution feedback, and paired evaluation results. Valid factor pairs are divided into successful and unsuccessful refinement sets

$$D_s = \left\{ \left( f(\tau_c), f(\tau_p) \right) \middle| \Delta q > 0 \right\} \tag{12}$$

$$D_f = \left\{ \left( f(\tau_c), f(\tau_p) \right) \middle| \Delta q \leq 0 \right\} \tag{13}$$

Here, $D_s$ is the set of successfully optimized parent-child factor pairs, which is used to summarize the experience of successful optimization. $D_f$ is the set of parent-child factor pairs for failed optimization, which is used to summarize the experience of failed optimization.

The extracted experience is incorporated into the refinement skill through iterative updates

$$\sigma_{s+1} = \mathrm{Apply}\left( C(\sigma_s), A(D_s), A(D_f) \right) \tag{14}$$

Here, $A$ denotes effective experience edits produced by reflection, $C$ denotes historical-experience compression, and $\mathrm{Apply}$ integrates effective and historical experience into a new skill. When the compression condition is not met, $C$ leaves the original content unchanged; when no effective edit is produced, the skill remains unchanged.

### 4.3.4 Validation-Based Skill Selection and Final Inference

The parent-factor library is divided into training and validation subsets using a fixed random split. The training subset provides paired feedback for skill updates, while the validation subset evaluates the refinement capability of each skill version under the same historical evaluation protocol. Given the validation score $\mathrm{H}(\sigma)$, the optimal refinement skill is selected as

$$\sigma^\star = \arg\max_{\sigma \in \mathrm{S}_{\mathrm{eval}}} H(\sigma) \tag{15}$$

The checkpoint is updated only when the validation score strictly exceeds the historical best; ties retain the earlier version. The best checkpoint determines the skill used in the end, while early stopping terminates training after a number of consecutive steps without validation improvement to control computational overhead.

After training, the best skill $\sigma^\star$ and the target model $M$ are fixed to generate child trajectories for the parent-trajectory set. Records including child-factor expressions, parent–child correspondences, skill versions, and execution status are saved to form a child-factor library for subsequent computation.

$$\tau_c^\star = G(M, \tau_p, \sigma^\star) \tag{16}$$

Overall, AlphaResearch integrates two self-evolution mechanisms: trajectory-level evolution for alpha discovery and skill-level evolution for alpha refinement. Rather than solely expanding the factor search space, AlphaResearch learns how to systematically improve refinement framework, extending automated alpha mining toward continuous and knowledge-driven alpha optimization.

# 5. Experiments

## 5.1 Experimental Setup

### 5.1.1 Data

To test the factor-mining performance of AlphaResearch on a broad dataset, we conduct experiments using stock data from the entire Chinese A-share market. The dataset contains daily price–volume data for all stocks in the Chinese market, including opening prices, high prices, low prices, closing prices, trading amounts, and trading volumes. We divide the dataset chronologically into a training set (trading days from January 1, 2016 to December 31, 2020), a validation set (trading days from January 1, 2021 to December 31, 2022), and a testing set (trading days from January 1, 2023 to October 31, 2026).

**Table 1: Comparison of AlphaResearch's Factor Prediction Power and Strategy Performance with baselines on CSI300. Bold numbers represent the best performance across all compared approaches, respectively. ↑/↓indicate higher/lower is better.**

**CSI300**

| **Methods** | | **Factor Predictive Power** | | | | **Strategy Performance** | | |
|---|---|---|---|---|---|---|---|---|
| | | IC↑ | RankIC↑ | ICIR↑ | RankICIR↑ | ARR↑ | SR↑ | CR↑ |
| **Machine Learning** | Linear | -0.0088 | -0.0207 | -0.0700 | -0.1207 | -3.36% | -0.1580 | -0.0850 |
| | MLP | -0.0035 | -0.0010 | -0.0293 | -0.0087 | -2.40% | -0.1343 | -0.0737 |
| | LightGBM | -0.0136 | -0.0216 | -0.1059 | -0.1664 | -4.48% | -0.2212 | -0.1053 |
| | XGBoost | -0.0011 | -0.0113 | -0.0115 | -0.1239 | -0.04% | -0.0018 | -0.0010 |
| | CatBoost | -0.0108 | -0.0201 | -0.0948 | -0.1632 | -1.99% | -0.0976 | -0.0517 |
| | DoubleEnsemble | -0.0128 | -0.0261 | -0.0971 | -0.1762 | -3.44% | -0.1683 | -0.0854 |
| **Deep Learning** | Transformer | -0.0111 | -0.0131 | -0.0824 | -0.0880 | 0.55% | 0.0283 | 0.0156 |
| | GRU | 0.0014 | 0.0018 | 0.0107 | 0.0149 | 3.34% | 0.1657 | 0.1080 |
| | LSTM | -0.0085 | -0.0040 | -0.0702 | -0.0352 | 0.67% | 0.0382 | 0.0252 |
| | ALSTM | 0.0052 | 0.0089 | 0.0471 | 0.0804 | 2.11% | 0.1152 | 0.0822 |
| | Mamba | -0.0157 | -0.0265 | -0.1177 | -0.2184 | -6.21% | -0.3089 | -0.1516 |
| **Factor Libraries** | Alpha101 | 0.0015 | 0.0154 | 0.0096 | 0.0902 | -0.16% | -0.0093 | -0.0051 |
| | Alpha360 | 0.0032 | 0.0193 | 0.0178 | 0.1023 | 1.14% | 0.0623 | 0.0413 |
| **LLM-based Agentic Factor Mining** | AlphaAgent | 0.0035 | 0.0202 | 0.0218 | 0.1227 | 4.45% | 0.2525 | 0.1665 |
| | RDAgent | 0.0032 | 0.0207 | 0.0188 | 0.1178 | 1.76% | 0.1027 | 0.0770 |
| | QuantaAlpha | 0.0049 | 0.0261 | 0.0303 | 0.1600 | 3.02% | 0.1864 | 0.1231 |
| | **AlphaResearch** | **0.0091** | **0.0329** | **0.0478** | **0.1683** | **4.87%** | **0.3034** | **0.2275** |

### *5.1.2 Metrics*

We evaluate factor-mining frameworks from two perspectives: factor predictive power and strategy performance. Factor predictive power is evaluated using IC, ICIR, RankIC and RankICIR, calculated from temporal cross-sectional data. Strategy performance is evaluated using annualized return (ARR), Sharpe ratio (SR), and Calmar ratio (CR). Detailed is provided in Appendix A.1.

### *5.1.3 Implementation details*

We choose ChatGPT-5.5 as the core LLM for AlphaResearch and the other LLM-based factor-mining frameworks. In order to maintain fairness at the factor level, we require each factor mining framework to only mine 150 factors. In terms of signal generation, LightGBM (Ke et al., 2017) is directly used to fit the future closing price return based on factors.

### *5.1.4 Baselines*

We compare AlphaResearch with 16 baselines grouped into four categories: conventional predictive models, deep-learning sequence models, public factor libraries, and LLM-based factor-mining frameworks. The six conventional predictive models include Linear, MLP (Rumelhart et al., 1986), LightGBM (Ke et al., 2017), XGBoost (Chen and Guestrin, 2016), CatBoost (Prokhorenkova et al., 2018), and DoubleEnsemble (Zhang et al., 2020). The five deep-learning sequence models include Transformer (Vaswani et al., 2017), GRU (Cho et al., 2014), LSTM (Hochreiter and Schmidhuber, 1997), ALSTM (Qin et al., 2017), and Mamba (Gu and Dao, 2023). The public factor-library baselines consist of the price–volume-computable subset of Alpha101 (Kakushadze, 2016) and Alpha360 (Yang et al., 2020). Finally, the LLM-based factor-mining baselines comprise RDAgent (Li et al., 2025), AlphaAgent (Tang et al., 2025), and QuantaAlpha (Han et al., 2026). Detailed is provided in Appendix A.2.

### *5.1.5 Backtest settings*

We use the Qlib framework for daily backtesting and adopt a TopDrop trading strategy: hold the M stocks with the highest scores and replace N stocks at each rebalance. We set M=100 and N=10. The buying fee rate is 0.0005, the selling fee rate is 0.0005, and the minimum commission is 5. Given the price-limit system in the Chinese stock market, we account for the inability to trade at the upper or lower price limit. Detailed is provided in Appendix A.3.

## 5.2 Main Results

Table 1 compares AlphaResearch with 16 baselines on two stock universes, CSI300 and CSI500, covering both factor predictive power and strategy performance. AlphaResearch achieves the best performance across all seven metrics on both stock universes. On CSI300, AlphaResearch achieves an IC of 0.0091, a RankIC of 0.0329, an ICIR of 0.0478, and a RankICIR of 0.1683, together with an annualized return of 4.87%, a Sharpe ratio of 0.3034, and a Calmar ratio of 0.2275. On CSI500, these indicators are 0.0152, 0.0433, 0.1138, 0.3009, 10.96%, 0.5743, and 0.4622. These results demonstrate consistent advantages in both factor predictive power and downstream portfolio performance across different stock universes.

Among conventional machine-learning models, XGBoost delivers the strongest strategy performance on both stock universes. On CSI300, all six machine-learning baselines exhibit negative IC, RankIC, and annualized returns. Compared with XGBoost, AlphaResearch improves annualized return, Sharpe ratio, and Calmar ratio by 4.91 percentage points, 0.3052, and 0.2285, respectively. On CSI500, although conventional machine-learning models achieve positive returns, AlphaResearch substantially outperforms XGBoost, increasing annualized return from 4.04% to 10.96% and Sharpe ratio from 0.1695 to 0.5743. The relatively limited performance of conventional machine-learning models suggests that directly modeling raw price-volume data may be insufficient to capture informative predictive patterns, highlighting the importance of feature engineering through systematic alpha mining.

**Table 2: Comparison of AlphaResearch's Factor Prediction Power and Strategy Performance with baselines on CSI500. Bold numbers represent the best performance across all compared approaches, respectively. ↑/↓indicate higher/lower is better.**

| **Methods** | | **Factor Predictive Power** | | | | **Strategy Performance** | | |
|---|---|---|---|---|---|---|---|---|
| | | IC↑ | RankIC↑ | ICIR↑ | RankICIR↑ | ARR↑ | SR↑ | CR↑ |
| **Machine Learning** | Linear | 0.0030 | 0.0148 | 0.0211 | 0.0922 | 2.43% | 0.1026 | 0.0578 |
| | MLP | -0.0044 | 0.0066 | -0.0312 | 0.0543 | 1.36% | 0.0615 | 0.0382 |
| | LightGBM | 0.0046 | 0.0141 | 0.0356 | 0.1333 | 2.54% | 0.1084 | 0.0700 |
| | XGBoost | 0.0056 | 0.0067 | 0.0553 | 0.0902 | 4.04% | 0.1695 | 0.1135 |
| | CatBoost | 0.0059 | 0.0132 | 0.0447 | 0.1324 | 1.97% | 0.0847 | 0.0548 |
| | DoubleEnsemble | 0.0043 | 0.0116 | 0.0368 | 0.1218 | 3.99% | 0.1683 | 0.1070 |
| **Deep Learning** | Transformer | 0.0068 | 0.0037 | 0.0516 | 0.0319 | 6.57% | 0.2363 | 0.1561 |
| | GRU | 0.0000 | 0.0069 | 0.0002 | 0.0601 | 3.09% | 0.1243 | 0.0850 |
| | LSTM | 0.0075 | 0.0255 | 0.0571 | 0.1780 | 5.79% | 0.2351 | 0.1379 |
| | ALSTM | 0.0093 | 0.0180 | 0.0802 | 0.1480 | 7.28% | 0.3328 | 0.2569 |
| | Mamba | 0.0014 | 0.0036 | 0.0129 | 0.0396 | 1.15% | 0.0447 | 0.0289 |
| **Factor Libraries** | Alpha101 | 0.0050 | 0.0240 | 0.0446 | 0.2115 | 1.48% | 0.0673 | 0.0414 |
| | Alpha360 | 0.0130 | 0.0397 | 0.0992 | 0.2916 | 5.48% | 0.2798 | 0.2014 |
| **LLM-based Agentic Factor Mining** | AlphaAgent | 0.0116 | 0.0338 | 0.0988 | 0.2894 | 6.58% | 0.3192 | 0.2262 |
| | RDAgent | 0.0141 | 0.0385 | 0.1005 | 0.2695 | 6.08% | 0.3052 | 0.2351 |
| | QuantaAlpha | 0.0128 | 0.0371 | 0.1016 | 0.2972 | 7.81% | 0.3893 | 0.2761 |
| | **AlphaResearch** | **0.0152** | **0.0433** | **0.1138** | **0.3009** | **10.96%** | **0.5743** | **0.4622** |

Among deep-learning models, ALSTM achieves the strongest predictive performance on CSI300, while GRU delivers the best strategy performance. Compared with ALSTM, AlphaResearch improves RankIC from 0.0089 to 0.0329 and RankICIR from 0.0804 to 0.1683, while exceeding GRU in annualized return by 1.53 percentage points. On CSI500, ALSTM achieves the highest IC and ICIR, whereas LSTM provides the strongest RankIC and RankICIR among deep-learning baselines. AlphaResearch outperforms both models across all predictive metrics and improves the annualized return and Sharpe ratio of ALSTM from 7.28% to 10.96% and from 0.3328 to 0.5743, respectively. These results suggest that increasing model complexity does not necessarily lead to superior predictive performance in noisy and non-stationary financial markets. Instead, extracting informative representations from raw price-volume data through effective feature engineering and alpha mining remains essential.

AlphaResearch also consistently outperforms both public factor-library baselines. Compared with Alpha360, the stronger of the two libraries, AlphaResearch improves RankIC from 0.0193 to 0.0329 on CSI300 and from 0.0397 to 0.0433 on CSI500, while increasing annualized returns by 3.73 and 5.48 percentage points, respectively. The relatively limited performance of public factor libraries may partly reflect alpha decay and market crowding arising from the widespread adoption of publicly available factors. As more market participants exploit similar predictive signals, their effectiveness may gradually diminish. This potential limitation highlights the importance of continuously discovering new factors and systematically refining existing ones to adapt to evolving market conditions.

Within the LLM-based agentic factor-mining category, AlphaResearch consistently achieves the best performance across all seven metrics on both stock universes. On CSI300, compared with other baselines, AlphaResearch improves IC, RankIC, ICIR, and RankICIR by 0.0042, 0.0068, 0.0175, and 0.0083, respectively. It also outperforms other baselines, in annualized return, Sharpe ratio, and Calmar ratio. On CSI500, AlphaResearch further surpasses RDAgent, AlphaAgent and QuantaAlpha in factor predictive power. These results establish AlphaResearch as the best-performing framework among the evaluated agentic alpha-mining approaches and support the effectiveness of integrating automated alpha discovery with systematic factor refinement.

To further evaluate the generalization ability of AlphaResearch across different stock-pool compositions, we conduct experiments on CSI300, representing large-cap stocks, CSI500, representing mid-cap stocks, and CSI800, which combines both, with additional results reported in Appendix C. The consistent advantages observed across CSI300 and CSI500 provide empirical evidence of the effectiveness of AlphaResearch across different market-capitalization segments.

**Table 3: The ablation experiments of AlphaResearch on CSI300 and CSI500 demonstrate the importance of the factor optimization module based on PFFR. ↑/↓indicate higher/lower is better.**

| **Methods** | | **Factor Predictive Power** | | | | **Strategy Performance** | | |
|---|---|---|---|---|---|---|---|---|
| | | IC↑ | RankIC↑ | ICIR↑ | RankICIR↑ | ARR↑ | SR↑ | CR↑ |
| **CSI300** | **AlphaResearch** | **0.0091** | **0.0329** | **0.0478** | **0.1683** | **4.87%** | **0.3034** | **0.2275** |
| | w/o Pairwise Feedback | 0.0050 | 0.0251 | 0.0258 | 0.1310 | 2.91% | 0.1688 | 0.1255 |
| | w/o Learning | 0.0071 | 0.0282 | 0.0378 | 0.1495 | 3.64% | 0.2187 | 0.1574 |
| | w/o PFFR | 0.0058 | 0.0290 | 0.0309 | 0.1563 | 4.52% | 0.2763 | 0.1978 |
| **CSI500** | **AlphaResearch** | **0.0152** | **0.0433** | **0.1138** | **0.3009** | **10.96%** | **0.5743** | **0.4622** |
| | w/o Pairwise Feedback | 0.0135 | 0.0362 | 0.1025 | 0.2554 | 6.09% | 0.3111 | 0.2182 |
| | w/o Learning | 0.0133 | 0.0379 | 0.1006 | 0.2719 | 9.14% | 0.4733 | 0.3652 |
| | w/o PFFR | 0.0131 | 0.0351 | 0.1003 | 0.2514 | 6.10% | 0.3096 | 0.2165 |

Overall, these results demonstrate the effectiveness of AlphaResearch as a two-stage self-evolving framework that integrates automated alpha discovery with PFFR-based refinement. Rather than relying solely on increasingly complex predictive models or continuously expanding the factor search space, AlphaResearch systematically improves the quality of factor representations through discovery and refinement. Its superior performance across all reported metrics on CSI300 and CSI500 highlights the potential of this integrated research paradigm. The individual contribution of PFFR is further investigated through ablation experiments and paired parent–child factor evaluations

## 6. Ablation Study

To verify the effectiveness of the proposed PFFR module and its internal mechanism, we conducted ablation experiments on two stock pools: CSI300 and CSI500. Specifically, we have designed the following three ablation variants:

- **w/o PFFR:** To verify the contribution of the PFFR module to the overall performance of AlphaResearch, we removed the complete factor optimization module and no longer optimized the parent factors generated in the first stage. Instead, we directly used the original parent factor library for trading signal generation and downstream strategy construction.
- **w/o Learning:** To verify the effectiveness of experience accumulation and skill learning mechanisms, we removed the iterative skill learning process from PFFR and directly used Initial Skills to guide the big language model to optimize the parent factors and generate a child factor library, in order to test whether the optimized skills after learning can provide factor optimization capabilities beyond the initial skills.
- **w/o Pairwise Feedback:** To verify the effectiveness of the parent-child factor relative feedback mechanism, we adopt an empirical screening mechanism based on the absolute predictive ability of sub factors. This method no longer extracts optimization experience based on the change in predictive ability of sub factors relative to the parent factor, but sorts them according to their predictive ability indicators, selects the top two sub factors for experience summary, and obtains the final best skill through skill update and selection mechanism.

As shown in Table 2, AlphaResearch consistently outperforms all ablation variants across both stock universes. PFFR improves factor predictive power and strategy performance, demonstrating the effectiveness of systematically refining existing factors. Experience accumulation enables the agent to learn reusable refinement skills, enhancing its factor optimization capability without updating the underlying LLM parameters. Pairwise feedback provides more effective guidance for skill learning than absolute child-factor performance evaluation. Notably, factor modification does not necessarily yield performance improvements, as ineffective feedback and insufficient experience accumulation may undermine the predictive value of existing factors. Moreover, removing pairwise feedback leads to greater reductions in RankIC and annualized returns than removing skill learning, further highlighting the importance of feedback design in the self-improvement of alpha mining frameworks.

## 7. Conclusion

We present AlphaResearch, a self-evolving agentic approach that integrates automated alpha discovery with systematic factor refinement. Through Pairwise Factor Feedback Refinement, AlphaResearch learns reusable refinement skills from paired parent–child factor evaluations, enabling the agent to progressively improve its factor optimization capability without updating the underlying LLM parameters. Extensive experiments across three Chinese equity universes demonstrate that AlphaResearch outperforms 16 baselines in both predictive quality and strategy performance. Beyond discovering new factors, AlphaResearch shifts the focus from exploring the factor search space to improving the search capability itself. These results suggest that the self-improvement of alpha mining frameworks offers a promising paradigm for deeper and more effective alpha discovery.

# SUMMARY OF THE APPENDIX

This appendix supplements the main paper with experimental settings (Appendix A), algorithm configuration (Appendix B), other main results(Appendix C), the recorded PFFR refinement-skill learning and checkpoint selection process (Appendix D), and a case study illustrating PFFR-guided parent–child factor refinement (Appendix E, Appendix F).

## Appendix Table of Contents

## A Experiment Settings

This section specifies the evaluation metrics, data partitions, portfolio construction, and baseline implementations used in the AlphaResearch experiments. Factor-level prediction, skill-checkpoint selection, and strategy-level performance are distinguished throughout, because they measure different aspects of the framework.

### A.1 Evaluation Metrics

**Factor predictive power.** For trading date $t$, let $f_t$ and $y_t$ denote a factor or model score and the realized return label on the same valid stock cross-section. IC is the Pearson correlation coefficient, used to measure the correlation between factor values and future returns, and can evaluate the stratification ability of factors or signals. RankIC is the Spearman correlation, obtained by replacing both vectors with their within-date ranks:

$$\mathrm{IC}_t = \mathrm{Corr}(f_t, y_t),$$

$$\mathrm{IC} = \mathrm{E}(\mathrm{IC}_t),$$

$$\mathrm{ICIR} = \frac{\mathrm{IC}}{\sigma(\mathrm{IC}_t)},$$

$$\mathrm{RankIC}_t = \mathrm{Corr}\big(\mathrm{rank}_t(f_t), \mathrm{rank}_t(y_t)\big),$$

$$\mathrm{RankIC} = \mathrm{E}(\mathrm{RankIC}_t),$$

$$\mathrm{RankICIR} = \frac{\mathrm{RankIC}}{\sigma(\mathrm{RankIC}_t)},$$

Here, $\sigma$ is the sample standard deviation across dates, with one degree of freedom subtracted from the denominator.

**Strategy performance.** Let $g_t$ and $c_t$ denote the daily return and cost fields in a Qlib report. The net strategy return and compounded net asset value are

$$r_t = g_t - c_t, \qquad V_t = \prod_{u \le t} (1 + r_u),$$

All strategy metrics below use this net-return and net-NAV pair.

$$\mathrm{ARR} = 252\bar{r}, \qquad \mathrm{Vol} = \sqrt{252}\, s(r), \qquad \mathrm{SR} = \frac{\mathrm{ARR}}{\mathrm{Vol}},$$

ARR uses arithmetic annualization. The Sharpe ratio assumes a zero risk-free rate. Maximum drawdown is reported as a positive loss magnitude in the paper:

$$\mathrm{MDD} = |\max_t \left(1 - \frac{V_t}{\max_{u \le t} V_u}\right)|, \qquad \mathrm{CR} = \frac{\mathrm{ARR}}{\mathrm{MDD}},$$

The maximum is taken over the recorded NAV rows.

## A.2 Baselines

The comparison includes four categories. Machine-learning baselines comprise Linear, MLP, LightGBM, XGBoost, CatBoost, and DoubleEnsemble. Deep-learning baselines comprise Transformer, GRU, LSTM, ALSTM, and Mamba. Public factor libraries comprise Alpha101 and Alpha360. LLM-based factor-mining baselines comprise RDAgent, AlphaAgent, and QuantaAlpha. Bibliographic entries for these methods are provided in the main reference list.

## A.3 Backtesting Setup

The experiments use daily Chinese A-share data. The six primitive variables are opening, highest, lowest, and closing prices, trading volume, and trading amount. Each observation is indexed by date and instrument. The supplied future-return label is loaded from the label dataset; the label-alignment audit uses

$$y_{i,t} = \frac{C_{i,t+2}}{C_{i,t+1}} - 1,$$

Among them, $C_{i,t}$ represents the closing price of stock i on the t-th day. In order to ensure that the predicted results can be actually traded, we choose the closing price yield from t+1 to t+2 as the future return label.

**Table A.1: Data partitions and their roles in the experiments.**

| Partition | Interval | Purpose |
|---|---|---|
| Training | 2016-01-01–2020-12-31 | Fit the predictive model and training-dependent preprocessing. |
| Validation | 2021-01-01–2022-12-31 | Evaluate development performance; early stopping only where configured. |
| Testing | 2023-01-01–2026-10-31 | Evaluate frozen factor and prediction score. |

To ensure robustness against outliers, the preprocessing pipeline includes forward-filling missing values, replacing infinite values, dropping samples with missing labels, and applying cross-sectional rank normalization (CSRankNorm) to both features and labels.

# B Algorithm Configuration

AlphaResearch first evolves factor-research trajectories and then optimizes existing factors using a learned skill document. A trajectory retains its hypothesis, expression, implementation, evaluation, feedback, and provenance. Supported mutation instructions include orthogonal, subtree, point, and hoist mutation. Orthogonal mutation requests a different economic direction; it does not mathematically orthogonalize factor values. The enabled operators and search budgets are determined by the archived run configuration.

For the implemented performance-ranked crossover branch, candidate parent combinations are evaluated by the sum of the ranks of their average absolute RankIC and average absolute RankICIR. For a candidate set $G$,

$$\mathrm{S(G)} = Rank\left(\frac{1}{|G|}\sum_{f \in G}|RankIC(f)|\right) + Rank\left(\frac{1}{|G|}\sum_{f \in G}|RankICIR(f)|\right),$$

For the combination of parent trajectories, the higher the score, the easier it is to participate in subsequent crossover, transmitting its own assumptions, factor expressions, and other information to the child trajectories. In order to de dimensionalize, we sorted both RankIC and RankICIR in the parent trajectory, obtained the sorted values, and then added them together. This prevents the situation where two different indicators rely too much on one indicator due to their different value ranges.

**Table B.1: Representative operators used in AlphaResearch factor expressions. The executable registry determines the exact operator-specific window and missing-value behavior.**

| Category | Operators | Description |
| --- | --- | --- |
| Arithmetic operations | +, -, *, / | Element-wise addition, subtraction, multiplication, and division. |
| Cross-sectional statistics and normalization | RANK, ZSCORE, NORMALIZE, WINSORIZE, MEAN, STD, SKEW, KURT, MEDIAN, SCALE, MAX, MIN | Within-date ranking, standardization, demeaning, clipping, distributional statistics, and scaling across instruments. |
| Historical shifts and changes | DELAY, DELTA, TS_PCTCHANGE | Instrument-wise lagged values, differences, and percentage changes. |
| Rolling aggregation and distributional statistics | TS_MEAN, TS_SUM, TS_MEDIAN, TS_STD, TS_VAR, TS_MIN, TS_MAX, TS_RANK, TS_ZSCORE, TS_MAD, TS_QUANTILE, PERCENTILE, SUMAC, PROD | Instrument-wise rolling aggregates, dispersion, extrema, ranks, standardized deviations, quantiles, and products. PERCENTILE also supports a nonrolling mode. |
| Positions of historical extrema | TS_ARGMAX, TS_ARGMIN, HIGHDAY, LOWDAY | Positions of the maximum or minimum within an instrument’s rolling window, expressed relative to the current observation. |
| Time-series dependence | TS_CORR, TS_COVARIANCE | Rolling correlation and covariance between two series. |
| Moving averages and decay weighting | SMA, EMA, WMA, DECAYLINEAR, TS_DECAY_EXP_WINDOW, TS_EWM_MEAN, TS_EWM_STD | Moving averages and linearly or exponentially weighted statistics. |
| Regression and reference sequences | REGBETA, REGRESI, SEQUENCE | Rolling regression slopes, last-observation regression residuals, and reference sequences for trend regression. |
| Mathematical and nonlinear transformations | ABS, SIGN, LOG, EXP, SQRT, INV, POW, FLOOR, SIGMOID, TANH | Element-wise absolute value, sign, logarithmic transformation, exponential, square root, reciprocal, power, floor, and bounded nonlinear mappings. |
| Conditional aggregation and filtering | COUNT, SUMIF, FILTER | Rolling counts of satisfied conditions, condition-weighted rolling sums, and conditional filtering. |
| Comparisons | GT, LT, GE, LE, EQ, NE; >, <, >=, <=, ==, != | Element-wise comparisons with index alignment. |

| Category | Operators | Description |
|---|---|---|
| Logical and conditional expressions | &&, \|\|, &, \|, WHERE, IF, condition ? A : B | Logical conjunction, disjunction, and conditional selection. |
| Technical indicators | MACD, RSI, BB_MIDDLE, BB_UPPER, BB_LOWER | Moving-average convergence/divergence, relative strength, and Bollinger-style bands. |

# C Other Main Results

**Table C.1: Comparison of AlphaResearch's Factor Prediction Power and Strategy Performance with baselines on the CSI800 Stock Pool. Bold numbers represent the best performance across all compared approaches, respectively. ↑/↓indicate higher/lower is better.**

| Methods | | Factor Predictive Power | | | | Strategy Performance | | |
|---|---|---|---|---|---|---|---|---|
| | | IC↑ | RankIC↑ | ICIR↑ | RankICIR↑ | ARR↑ | SR↑ | CR↑ |
| **Machine Learning** | Linear | -0.0029 | 0.0007 | -0.0291 | 0.0048 | -1.56% | -0.0662 | -0.0376 |
| | MLP | -0.0031 | 0.0082 | -0.0271 | 0.0603 | -3.41% | -0.1611 | -0.0786 |
| | LightGBM | -0.0048 | -0.0045 | -0.0461 | -0.0522 | -5.50% | -0.2199 | -0.1127 |
| | XGBoost | -0.0001 | -0.0042 | -0.0015 | -0.0620 | -5.99% | -0.2458 | -0.1288 |
| | CatBoost | -0.0019 | -0.0052 | -0.0191 | -0.0636 | -2.55% | -0.1009 | -0.0557 |
| | DoubleEnsemble | -0.0046 | -0.0093 | -0.0456 | -0.0989 | -4.89% | -0.1926 | -0.1063 |
| **Deep Learning** | Transformer | 0.0004 | 0.0042 | 0.0042 | 0.0433 | 5.29% | 0.2357 | 0.1785 |
| | GRU | 0.0043 | 0.0070 | 0.0461 | 0.0687 | 4.10% | 0.1695 | 0.1156 |
| | LSTM | -0.0018 | 0.0007 | -0.0192 | 0.0070 | 0.98% | 0.0434 | 0.0232 |
| | ALSTM | 0.0033 | 0.0154 | 0.0292 | 0.1358 | 2.04% | 0.0959 | 0.0654 |
| | Mamba | -0.0057 | -0.0060 | -0.0585 | -0.0677 | -2.25% | -0.0880 | -0.0488 |
| **Factor Libraries** | Alpha101 | 0.0028 | 0.0230 | 0.0251 | 0.1965 | -2.58% | -0.1319 | -0.0770 |
| | Alpha360 | 0.0064 | 0.0275 | 0.0499 | 0.1970 | 2.01% | 0.0962 | 0.0635 |
| **LLM-based Agentic Factor Mining** | AlphaAgent | 0.0083 | 0.0258 | 0.0683 | 0.2108 | 9.59% | 0.4840 | 0.3211 |
| | RDAgent | 0.0085 | 0.0280 | 0.0649 | 0.2017 | 2.92% | 0.1378 | 0.0853 |
| | QuantaAlpha | 0.0096 | 0.0294 | 0.0708 | 0.2053 | 4.70% | 0.2285 | 0.1521 |
| | **AlphaResearch** | **0.0110** | **0.0353** | **0.0760** | **0.2301** | **10.21%** | **0.6423** | **0.5257** |

**Table C.2: The ablation experiments of AlphaResearch on CSI800 demonstrate the importance of the factor optimization module based on PFFR. ↑/↓indicate higher/lower is better.**

| Methods | | Factor Predictive Power | | | | Strategy Performance | | |
|---|---|---|---|---|---|---|---|---|
| | | IC↑ | RankIC↑ | ICIR↑ | RankICIR↑ | ARR↑ | SR↑ | CR↑ |
| **CSI800** | **AlphaResearch** | **0.0110** | **0.0353** | **0.0760** | **0.2301** | **10.21%** | **0.6423** | **0.5257** |
| | w/o Pairwise Feedback | 0.0074 | 0.0265 | 0.0590 | 0.2005 | 5.81% | 0.3195 | 0.2381 |
| | w/o Learning | 0.0096 | 0.0330 | 0.0694 | 0.2288 | 6.94% | 0.4152 | 0.3319 |
| | w/o PFFR | 0.0091 | 0.0301 | 0.0728 | 0.2280 | 7.56% | 0.4156 | 0.2978 |

# D PFFR on CSI500

We choose the PFFR experiment on the CSI500 stock pool as an example. Of 150 parent tasks, 105 were assigned to learning the skill and 45 to selecting checkpoints (split seed 42). The language model remained fixed. In batches of 16 training tasks it generated a child for each parent under the current skill. Execution feedback from successful and unsuccessful edits was distilled into revisions of the skill text. The evaluations used for skill development were restricted to 2016–2022.

Each current score is a success fraction on the same 45 selection tasks. We first compute q(f), the absolute value of the time-averaged daily cross-sectional Spearman correlation with forward returns. A task counts as successful only if the paired evaluation is valid and q(child) exceeds q(parent); ties do not count. The magnitude of an improvement is diagnostic and does not give a task extra weight.

The initial skill improved 23/45 tasks (51.11%). New records were set at steps 3 (24/45), 6 (28/45) and 13 (29/45). Step 13 therefore improved on initialization by six tasks, or 13.33 percentage points. Ten further updates failed to exceed it.

**Table D1. Complete CSI500 checkpoint history. Read down the left block (steps 0–11), then down the right block (12–23). The running best retains the earliest step attaining the highest score so far.**

| Step | Current | Best | Best step | Step | Current | Best | Best step |
| --- | --- | --- | --- | --- | --- | --- | --- |
| 0 (initial) | 51.11% | 51.11% | 0 | 12 | 51.11% | 62.22% | 6 |
| 1 | 48.89% | 51.11% | 0 | 13 | 64.44% | 64.44% | 13 |
| 2 | 35.56% | 51.11% | 0 | 14 | 62.22% | 64.44% | 13 |
| 3 | 53.33% | 53.33% | 3 | 15 | 51.11% | 64.44% | 13 |
| 4 | 46.67% | 53.33% | 3 | 16 | 53.33% | 64.44% | 13 |
| 5 | 48.89% | 53.33% | 3 | 17 | 53.33% | 64.44% | 13 |
| 6 | 62.22% | 62.22% | 6 | 18 | 57.78% | 64.44% | 13 |
| 7 | 57.78% | 62.22% | 6 | 19 | 55.56% | 64.44% | 13 |
| 8 | 55.56% | 62.22% | 6 | 20 | 57.78% | 64.44% | 13 |
| 9 | 44.44% | 62.22% | 6 | 21 | 53.33% | 64.44% | 13 |
| 10 | 60.00% | 62.22% | 6 | 22 | 51.11% | 64.44% | 13 |
| 11 | 60.00% | 62.22% | 6 | 23 | 46.67% | 64.44% | 13 |

## E The best skill on CSI500

The selected document is the skill of the 13th step. Its text matches the exported CSI500 Best Skill byte for byte; the child-library records identify step 13. The skill combines standing instructions, compacted earlier feedback and recent dated lessons.

### E.1 What the checkpoint tells the generator to change

**Table E1. Selected instructions from the CSI500 step-13 Best Skill (English translation and condensation). The source labels identify where each instruction occurs in the original document.**

| Source in Best Skill | Instruction |
| --- | --- |
| Standing workflow | Diagnose one problem in an existing parent. Make one attributable edit, preserve the economic hypothesis and specify when the edit might fail. |
| Step 12: success lesson | For an intraday reversal with a long upper shadow and a weak close, replace the weak-close term based on the distance from the daily high with a deviation from VWAP. Keep the upper-shadow term, range normalization and outer cross-sectional rank unchanged. |
| Step 13: success lesson | In a different parent, extend a 10-day momentum-confirmation window to 20 days to match its price-range horizon. Preserve the 0.675 range anchor, the component ranks and their multiplicative interaction. |
| Step 13: failure lesson | When an informative event signal already takes few distinct values, protect its coverage and ordering. Do not change a threshold, window or price anchor merely because the replacement sounds smoother; identify the defect and the expected change in ordering first. |

The weak-close instruction is a conditional proposal, not a general preference for VWAP. It addresses a particular mismatch: distance from the highest print measures a retreat from an extreme, whereas distance from the volume-weighted price asks where the close lies relative to the prices at which shares traded. Appendix F tests this precise substitution.

## F A worked refinement: identifying a weak close

The parent Upper_Shadow_Weak_Close_Mean_1D and its child Upper_Shadow_VWAP_Weak_Close_1D belong to the same CSI500 library. The child’s modification record describes exactly the substitution retained in the step-12 success lesson of the selected skill.

Let H, L, O, C and V denote the daily high, low, open, close and VWAP, respectively, and let R denote a same-day cross-sectional rank. Both versions average an upper-shadow component and a weak-close component before ranking. Only the reference price in the second component changes.

**Table F1. Exact parent and child construction, written with shared terms to isolate the edit.**

| Component | Definition |
|---|---|
| Daily range and upper shadow | $A = H - L + 10^{-8}$; $U = (H - \max(O, C)) / A$ |
| Parent | $R((U + (H - C) / A) / 2)$ |
| Child | $R((U + (V - C) / A) / 2)$ |

For two stocks with identical OHLC prices, the parent assigns the same value even if most shares traded near the high in one stock and near the low in the other. The child can distinguish them: given the same close and range, a higher VWAP yields a larger weak-close component. This explains how the edit can change the ordering.

### F.1 Prediction-period results

**Table F2. Evaluate the parent-child factors on the CSI500 stock pool using the testing set time.**

| Measure | Parent | Child | Child − parent |
|---|---|---|---|
| RankIC | 0.0014 | 0.0281 | +0.0267 |
| RankICIR | 0.0101 | 0.1513 | +0.1412 |
| IC | 0.0012 | 0.0053 | +0.0042 |
| ICIR | 0.0093 | 0.0332 | +0.0239 |

The parent factor represented a weak close by its distance below the daily high. This measure cannot distinguish two stocks with identical OHLC prices even if most trading occurred above the close for one stock and below it for the other. The lesson identified this limitation and proposed a specific edit: replace the daily high with vwap only in the weak-close term. The child therefore uses vwap in place of H, while preserving the upper-shadow term, the daily-range normalization, the equal weighting of the two components, and the final cross-sectional rank.

This substitution changes what counts as evidence of a weak close. The parent asks how far the price retreated from its intraday peak; the child asks whether it closed below the volume-weighted price at which shares traded. Holding the OHLC inputs fixed, a higher VWAP now produces a larger weak-close score, allowing the child to distinguish stocks that the parent would tie. Over the CSI500 testing period (January 2023–October 2026), RankIC increased from 0.0014 to 0.0281 (+0.0267), and RankICIR rose from 0.0101 to 0.1513 (+0.1412). These results document how a specific instruction translated into a measurable change in ranking performance.